\pdfoutput=1
\documentclass[11pt]{article}

\usepackage[preprint]{acl}

\usepackage{times}
\usepackage{latexsym}

\usepackage[T1]{fontenc}

\usepackage[utf8]{inputenc}

\usepackage{microtype}

\usepackage{inconsolata}

\usepackage{graphicx}

\usepackage{enumitem}
\usepackage{amsfonts}
\usepackage{amsmath}
\usepackage{amssymb}
\usepackage{booktabs}
\usepackage{graphicx}
\usepackage{colortbl}
\usepackage{float}
\usepackage{algorithm}
\usepackage{algpseudocode}
\usepackage{quoting}
\usepackage{csquotes}
\usepackage{booktabs}
\usepackage{multirow}
\usepackage{tabularx}
\usepackage{xcolor}
\usepackage{titlesec}
\usepackage{xcolor}
\usepackage[most]{tcolorbox}
\tcbuselibrary{breakable} %

\newtcolorbox{aiprompt}[2][]{
  width=\linewidth,                 %
  colback=gray!4!white,
  colframe=gray!70!black,
  fonttitle=\small\bfseries,
  fontupper=\fontsize{8.5pt}{10.5pt}\selectfont\ttfamily, %
  title={#2},
  arc=1.5mm,
  boxrule=0.4pt,
  left=2mm, right=2mm, top=1.5mm, bottom=1.5mm, %
  breakable,
  before upper={\raggedright\sloppy\hyphenchar\font=`\-}, %
  #1
}

\usepackage{listings}
\lstdefinelanguage{json}{
  morestring=[b]",
  morestring=[s]{"}{"},
  morecomment=[l]{//},
  morekeywords={true,false,null},
  sensitive=false,
  alsoletter={:},
  moredelim=[l][\color{gray!60!black}\bfseries]{"},
  moredelim=[s][\color{gray!60!black}\bfseries]{:}{,},
  stringstyle=\color{gray!80!black},
  keywordstyle=\color{blue}\bfseries,
  commentstyle=\color{gray}\itshape
}
\tcbuselibrary{listings,breakable}

\newtcblisting{aioutputjson}[2][]{
  width=\linewidth,
  colback=gray!2!white,
  colframe=gray!65!black,
  fonttitle=\small\bfseries,
  title={#2},
  arc=0mm,
  boxrule=0pt,
  leftrule=2.5pt,              %
  left=2mm, right=2mm, top=1.5mm, bottom=1.5mm,
  breakable,
  listing only,
  listing options={
    language=json,
    basicstyle=\fontsize{7.5pt}{9.5pt}\ttfamily, %
    breaklines=true,                             %
    breakatwhitespace=false,                     %
    tabsize=2,
    showstringspaces=false,
    keywordstyle=\bfseries,
    stringstyle=\color{gray!80!black}
  },
  #1
}

\titlespacing*{\paragraph}{0pt}{1ex}{1em}

\setlist[itemize]{noitemsep}
\setlist[enumerate]{noitemsep}

\title{Pareto Optimization with Agents: A Comparison of Reward Representations in Two Materials Design Tasks}

\author{
  \textbf{Satanu Ghosh\textsuperscript{1}},
  \textbf{Collin Holgate\textsuperscript{2}},
  \textbf{Neal R. Brodnik\textsuperscript{2}},
  \textbf{Doug Downey\textsuperscript{4}},
\\
  \textbf{Samantha Daly\textsuperscript{3}},
  \textbf{Tresa M. Pollock\textsuperscript{2}},
  \textbf{Samuel Carton\textsuperscript{1}}
\\
  \textsuperscript{1}Department of Computer Science, University of New Hampshire
\\
  \textsuperscript{2}Materials Department, University of California, Santa Barbara
\\
  \textsuperscript{3}Department of Mechanical Engineering, University of California, Santa Barbara
\\
  \textsuperscript{4}Allen Institute for Artificial Intelligence
\\
  \small{\texttt{\{satanu.ghosh, samuel.carton\}@unh.edu}}
\\
  \small{\texttt{\{holgate, nrbodnik, tresap, samdaly\}@ucsb.edu}}
\\
  \small{\texttt{dougd@allenai.org}}
}

\begin{document}
\maketitle
\begin{abstract}

Large language model (LLM)-based agentic workflows for autonomous scientific discovery hold enormous potential for accelerating science, but produce solutions that are difficult for scientists to verify or reason over. Multiobjective Pareto learning offers a potential solution: an agent that iteratively explores the Pareto frontier of a problem can reveal trends, trade-offs, and knowledge gaps in the solution space. However, it is unclear what kind of feedback an LLM agent needs to explore the Pareto frontier effectively. In this paper we explore the effect of different forms of feedback on the performance of a generator-evaluator workflow: a scalarized score, multiobjective score vectors, LLM-written textual feedback, or vectors combined with text. We test these on two structurally different problems under a budget of 1,000 oracle calls: BCC/B2 superalloy design with 8 objectives, and multi-objective molecular design built on the PMO benchmark with 4-6 objectives. In every setting, multiobjective feedback outperforms scalarized feedback; multivariate score vectors are the most consistent choice, but which type is best depends on the LLM backbone and the task. LLM agents also achieve higher hypervolume than the evolutionary baselines NSGA-II, NSGA-III, and KGB-DMOEA in every alloy experiment and in 23 of 24 molecular design experiments.

\end{abstract}

\section{Introduction}

Agentic workflows underpinned by frontier-strength large language models (LLMs) have attracted significant attention for their potential in automated scientific discovery (ASD). A key role for agentic systems in the scientific discovery pipeline is \textbf{hypothesis generation}: automating the iterative process of creating, testing, and revising hypotheses toward a scientific design goal such a new alloy, machine learning algorithm or pharmaceutical drug~\cite{gridach_agentic_2025,zhou_autonomous_2026}.

\begin{figure}[t!]
    \centering
    \includegraphics[width=.9\linewidth]{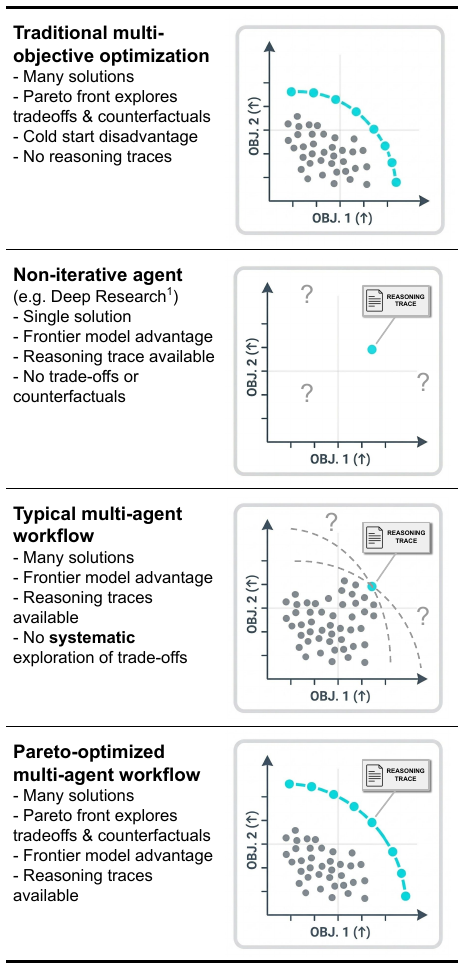}
    \caption{Comparison of approaches for automated scientific discovery for generalized multiobjective design problem, e.g., alloy discovery.}
    \label{fig:approach_comparison}
\end{figure}

This type of agentic ASD can be formulated as \textbf{black-box optimization (BO)} against the empirical performance of the generated hypotheses (or a proxy thereof)--the workflow proposes one or more candidate solutions, evaluates them using an external tool or specialized subagent, then refines its candidates, iterating until some stopping condition is met.
Compared to older analogous approaches in computational science such as high-throughput screening and inverse design~\cite{zunger_inverse_2018}, an LLM-powered agentic workflow benefits from numerous advantages, including parametric world knowledge, tool use such as retrieval over scientific literature and use of scientific software, and expert-level reasoning.

Scientific design problems are often multi-objective, seeking to optimize many contradictory goals simultaneously. Lacking a single dominant solution, multiobjective optimization (MOO) seeks to optimize the volume under the \textbf{Pareto frontier} (or front) of non-dominated solutions which cannot be improved on one objective without worsening on at least one other objective.
While there is a large existing body of work on multiobjective optimization~\cite{sharma_comprehensive_2022} (Fig.~\ref{fig:approach_comparison}, top), explicit MOO has not yet become widespread in the literature on agentic systems for ASD. Agentic systems are commonly applied to multiobjective problems, but typically avoid directly optimizing the Pareto front, often by scalarizing to a single reward score (e.g., \citet{yang_autonomous_2026,li_wmllm_2026}).

Solving multiobjective scientific design problems in a non-multiobjective manner causes problems.
When a non-iterative agent such as Gemini Deep Research\footnote{https://gemini.google/overview/deep-research/} suggests a candidate solution such as a new alloy composition, it can produce a detailed reasoning trace justifying that solution, but it does not systematically present alternative solutions or the trade-offs between them and its chosen solution (Fig.~\ref{fig:approach_comparison}, top middle). By contrast, a typical iterative agentic system optimizing against a scalarized objective will generate alternative solutions, but not systematically, and the resulting solution set may not truly illustrate the trade-offs inherent in the problem (Fig.~\ref{fig:approach_comparison}, bottom middle).

In either case, it is difficult for a human scientist to understand or assess the output from such a system. \textbf{While a reasoning trace, if assumed to be faithful, can justify the ``why?'' of an individual solution, it cannot speak to the ``why not?'' of plausible alternatives}--only a systematic exploration of the Pareto front can address this.

To create natively multiobjective agentic ASD workflows, a key question is how to perform effective agentic Pareto front optimization in the first place. How should multivariate reward be represented and incorporated into the generate-observe-refine loop of agentic hypothesis generation? While prior work has investigated certain other aspect of closed-loop, feedback-driven multiobjective optimization (e.g. \cite{ran2025exllm,zhang2025aflow,xu2025amem,xiong2025memory,zhang2026ace}), we are not aware of an existing such comparison in an ASD setting.

In this paper, we compare reward feedback mechanisms for multiobjective black-box optimization using iterative agentic systems in the materials discovery domain, including the Practical Molecular Optimization (PMO) benchmark~\cite{gao2022sample}, and a case study in high-entropy alloy design~\cite{george_high-entropy_2019, cantor2014multicomponent} using feedback from CALPHAD thermodynamic simulation software~\cite{andersson_thermo-calc_2002}. We implement a simple generator-evaluator agentic workflow (Fig \ref{fig:feedback_comparison}), and compare the effectiveness of differing feedback mechanisms and optimization objectives on the quality of generated candidates in the two domains. Specifically, we compare conventional scalarized reward against raw multiobjective reward, verbal analysis produced by a \textit{Reflector} subagent, and a combination thereof.

We find that explicit Pareto front optimization outperforms scalarized objectives in most respects, producing both stronger and more diverse solution populations in both domains. This suggests that in addition to the potential usability benefits described in Figure \ref{fig:approach_comparison}, Pareto learning holds practical performance benefits for iterative agentic ASD that could extend to domains beyond materials. Our results also shed light on the role of verbalized intermediate analysis as a form of inter-agent communication in agentic optimization.

All code and public data will be released.

\section{Related work}

\paragraph{Agentic scientific discovery} LLM-powered agents for autonomous scientific discovery have attracted great attention, with recent surveys emphasizing varying differentiators including mechanisms \cite{ren_towards_2026}, informational entropy \cite{zhou_autonomous_2026}, scientific domains \cite{wei_ai_2025}, and roles in the scientific workflow \cite{gridach_agentic_2025,hartung_ai_2025}. Common themes include (1) agentic science as an incipient paradigm shift, (2) the varying possible degrees of autonomy in scientific agents; and (3) the need for approaches to interface between agentic discoveries and human knowledge for governance, verification, and alignment.

There has been an enormous proliferation of agentic discovery systems across many fields of science, recent examples of which include AI Scientist \cite{yamada_ai_2025}, DeepMind's Co-Scientist \cite{gottweis_accelerating_2026} and AlphaEvolve \cite{novikov_alphaevolve_2025}, and CodeScientist \cite{jansen_codescientist_2025}. In the materials domain specifically, recent examples include PRIM \cite{lai_prim_2025}, MAPPS \cite{zhou_toward_2025}, LLMatDesign \cite{jia_llmatdesign_2024}, and AtomAgents \cite{ghafarollahi_automating_2025}. Common elements include the use of specialized agents performing different roles in an iterative loop with feedback from either critic agents, external tools such as scientific simulation tools, or real experimental results.

\paragraph{Multiobjective optimization}

The two basic approaches to multiobjective optimization are (1) to scalarize the competing objectives to a single value to optimize; and (2) Pareto-based methods that develop a front of non-dominated solutions whose quality can be measured with metrics such as hypervolume \cite{fromer_computer-aided_2023}. Pareto-based methods include multiobjective Bayesian optimization, swarm-based methods, and evolutionary (i.e., genetic) algorithms (EAs) \cite{sharma_comprehensive_2022}. Key examples of the latter type include NSGA-II \cite{deb2002fast} and its extension NSGA-III \cite{deb2013evolutionary}, which iterate between generating new candidates through crossover and mutation and keeping the best ones through non-dominated sorting, gradually pushing out the Pareto front.

LLM-based agentic systems have shown promise in closed-loop, feedback-driven multiobjective optimization~\citep{ran2025exllm}, and prior work has studied workflow optimization~\citep{zhang2025aflow}, memory management~\citep{xu2025amem,xiong2025memory}, and context optimization~\citep{zhang2026ace}. However, it remains unclear what form this feedback should take.
Some work has compared or parameterized feedback mechanisms, including scalar and free-form linguistic feedback as well as feedback conveying performance, explanations, or suggestions as reward mechanisms for reinforcement learning~\citep{shinn2023reflexion,cheng2023llfbench}. To our knowledge, there has been no such systematic comparison for iterative agentic workflows in ASD.

\paragraph{High-entropy alloys}

High-entropy alloys (HEAs), also called multi-principal element alloys, are metals made from near-equal amounts of several elements, and can exhibit higher strength, hardness, and thermal/chemical stability than single-principal-element systems (e.g., iron/steel alloys, aluminum alloys) \cite{senkov2011mechanical, miracle2017critical}. Traditional optimization methods are commonly used for this challenging high-dimensional design space \cite{vecchio2021high, flores2026data}, frequently in conjunction with simulation software such as Thermo-Calc for calculation of phase diagrams (CALPHAD) \cite{andersson_thermo-calc_2002}.

A recent agentic system for alloy design using feedback from CALPHAD is \citet{yang_autonomous_2026}, which used a scalarized objective. In our case study we focus specifically on BCC/B2 superalloys: HEAs that combine a disordered body-centered-cubic (BCC) phase with an ordered B2 superlattice phase, which are known for their strength and stability at high temperatures \cite{senkov2018development}.

\section{Problem Formulation}

Following \citet{belakaria2019max}, we consider multi-objective black-box optimization with expensive function evaluations, which we refer to as sample-efficient multi-objective black-box optimization (SE-MOBO): a learning algorithm optimizes multiple objectives with (1) a large search space; (2) an expensive black-box oracle; and (3) a strict budget on the number of oracle evaluations.

We consider a search space $\mathcal{X}$ evaluated by an expensive vector-valued oracle $\mathbf{f}: \mathcal{X} \to \mathbb{R}^m$ under a strict budget $B$. Objectives are scaled via a normalization map $\phi$ so that higher values are universally better, allowing the definition of candidate dominance ($\succ$) and the Pareto front $\mathrm{PF}(\mathcal{A})$. Our key optimization objective is hypervolume $\mathrm{HV}(\mathcal{A};\mathbf{r})$ relative to a reference point $\mathbf{r}$. To guide optimization, algorithms maintain a compressed information state $\mathcal{M}_t$ (subject to a capacity constraint $C$) from historical observations, using a proposal policy $\pi$ to iteratively select new batches of candidates, with the ultimate goal of maximizing hypervolume within budget $B$ beyond an initial seed set $\mathcal{S}_0$.

See Appendix for further details.

\subsection{Task 1: Multi-Objective Molecular Design}
\label{sec:mol}
This task follows the many-objective molecular design setup of \citet{shin2024dynamic}, which is built on the Practical Molecular Optimization (PMO) benchmark \cite{gao2022sample}. It produces SMILES strings of drug-like molecules that optimize 4, 5, or 6 molecular properties.

\paragraph{Search Space: }
Let $\Sigma_{\mathrm{SMILES}}^*$ denote the set of all strings over the SMILES alphabet. The molecular search space is the subset of chemically valid strings, i.e., those parseable by RDKit\footnote{https://www.rdkit.org/}:

\begin{small}
    $\mathcal{X}_{\mathrm{mol}} = \{ x \in \Sigma_{\mathrm{SMILES}}^* \mid \mathrm{RDKit\text{-}parseable}(x)\}$
\end{small}

\paragraph{Oracle: }
The oracle $\mathbf{f}_{\mathrm{mol}} : \mathcal{X}_{\mathrm{mol}} \to [0,1]^m$, with $m \in \{4, 5, 6\}$, uses property oracles from the Therapeutics Data Commons (TDC) \cite{huang2021therapeutics}. The 4- and 5-objective sets follow \citet{shin2024dynamic}; for the 6-objective set, we add LogP:
\begin{itemize}
    \item 4 objectives: $\mathrm{GSK3\beta} + \mathrm{JNK3} + \mathrm{QED} + \mathrm{SA}$
    \item 5 objectives: $\mathrm{GSK3\beta} + \mathrm{JNK3} + \mathrm{QED} + \mathrm{SA} + \mathrm{DRD2}$
    \item 6 objectives: $\mathrm{GSK3\beta} + \mathrm{JNK3} + \mathrm{QED} + \mathrm{SA} + \mathrm{DRD2} + \mathrm{LogP}$
\end{itemize}
$\mathrm{GSK3\beta}$ and $\mathrm{JNK3}$ are predicted inhibition scores against two kinase targets associated with Alzheimer's disease; $\mathrm{QED}$ is the quantitative estimate of drug-likeness; and $\mathrm{DRD2}$ is a predicted activity score for the dopamine D2 receptor. These four lie in $[0,1]$ and are maximized. $\mathrm{SA}$ is the synthetic accessibility score, which ranges from 1 (easy to synthesize) to 10 (hard); we use $(10 - \mathrm{SA})/9$, so that higher values mean easier synthesis. $\mathrm{LogP}$ is the octanol--water partition coefficient, a measure of lipophilicity; we use $(\mathrm{LogP} + 4)/12$, which maps LogP values in $[-4, 8]$ to $[0, 1]$. Following PMO, we measure cost as the number of oracle calls.

\paragraph{Setup: }
The seed set $\mathcal{S}_0$ consists of $|\mathcal{S}_0| = 60$ molecules sampled from ZINC-250K (249,455 molecules) \cite{gomez2018automatic}. The oracle budget is $B_{\mathrm{mol}} = 1000$ oracle calls, compared with 10,000 in \citet{shin2024dynamic}. The reference point is $\mathbf{r}_{\mathrm{mol}} = \mathbf{0} \in \mathbb{R}^m$. Apart from the seed set and the budget, our setup follows \citet{shin2024dynamic}.

\subsection{Task 2: BCC/B2 Alloy Design}
\label{sec:alloy}
This task seeks compositions for novel BCC/B2 alloys, optimizing 8 objectives covering supply risk, density, and thermodynamic properties.

\paragraph{Search Space: }
The search space is defined over a set $\mathcal{E}$ of $|\mathcal{E}| = 15$ alloying elements available in the Thermo-Calc TCHEA database. A candidate alloy is represented by its mole fractions, a vector $\mathbf{c} = (c_1, \dots, c_{|\mathcal{E}|})$ on the probability simplex:

\begin{center}
\small
$\mathcal{X}_{\mathrm{alloy}} = \{ \mathrm{str}(\mathbf{c}) \mid \mathbf{c} \in \Delta^{|\mathcal{E}|-1} \},$
\end{center}

\noindent where $\mathrm{str}(\cdot)$ maps $\mathbf{c}$ to a canonical formula string (e.g., $\mathrm{Al}_{0.35}\mathrm{Ni}_{0.25}\mathrm{Ti}_{0.4}$).

\paragraph{Oracle: }
The oracle $\mathbf{f}_{\mathrm{alloy}}: \mathcal{X}_{\mathrm{alloy}} \to \mathbb{R}^8$ comprises $m = 8$ objectives: (1) resource abundance of the constituent elements; (2, 3) supply concentration of the constituent elements in current production and in reserves, measured by the Herfindahl--Hirschman index (HHI) \cite{united_states_herfindahl-hirschman_2024}; (4) alloy density; and (5--8) Thermo-Calc-simulated thermodynamic properties that indicate alloy strength and processability: (5) the maximum operating temperature; (6) the size of the temperature window in which the BCC/B2 microstructure can be obtained; (7) the overall thermal stability of the BCC/B2 phases; and (8) the structural compatibility of the two phases, which is necessary for a mechanically strong and stable alloy. These objectives were established with input from experts on BCC/B2 alloy design.

\paragraph{Setup: }
The seed set $\mathcal{S}_0$ consists of $|\mathcal{S}_0| = 30$ alloys sampled from 59 known BCC/B2 compositions \cite{borg2020expanded, kube2024navigating}. The oracle budget is $B_{\mathrm{alloy}} = 1000$ calls to Thermo-Calc on new candidates. Each raw objective is z-score normalized using seed-set statistics, mapped to $[0,1]$, and oriented so that higher is better, giving $\tilde{f}_i(x) \in [0, 1]$. The reference point is $\mathbf{r}_{\mathrm{alloy}} = (-0.1, \ldots, -0.1) \in \mathbb{R}^8$, so the theoretical maximum is $\mathrm{HV} = 1.1^8 \approx 2.144$, reached by a candidate scoring $1.0$ on all 8 objectives.

\section{Methods}

\begin{figure*}[t!]
    \centering
    \includegraphics[width=1\textwidth]{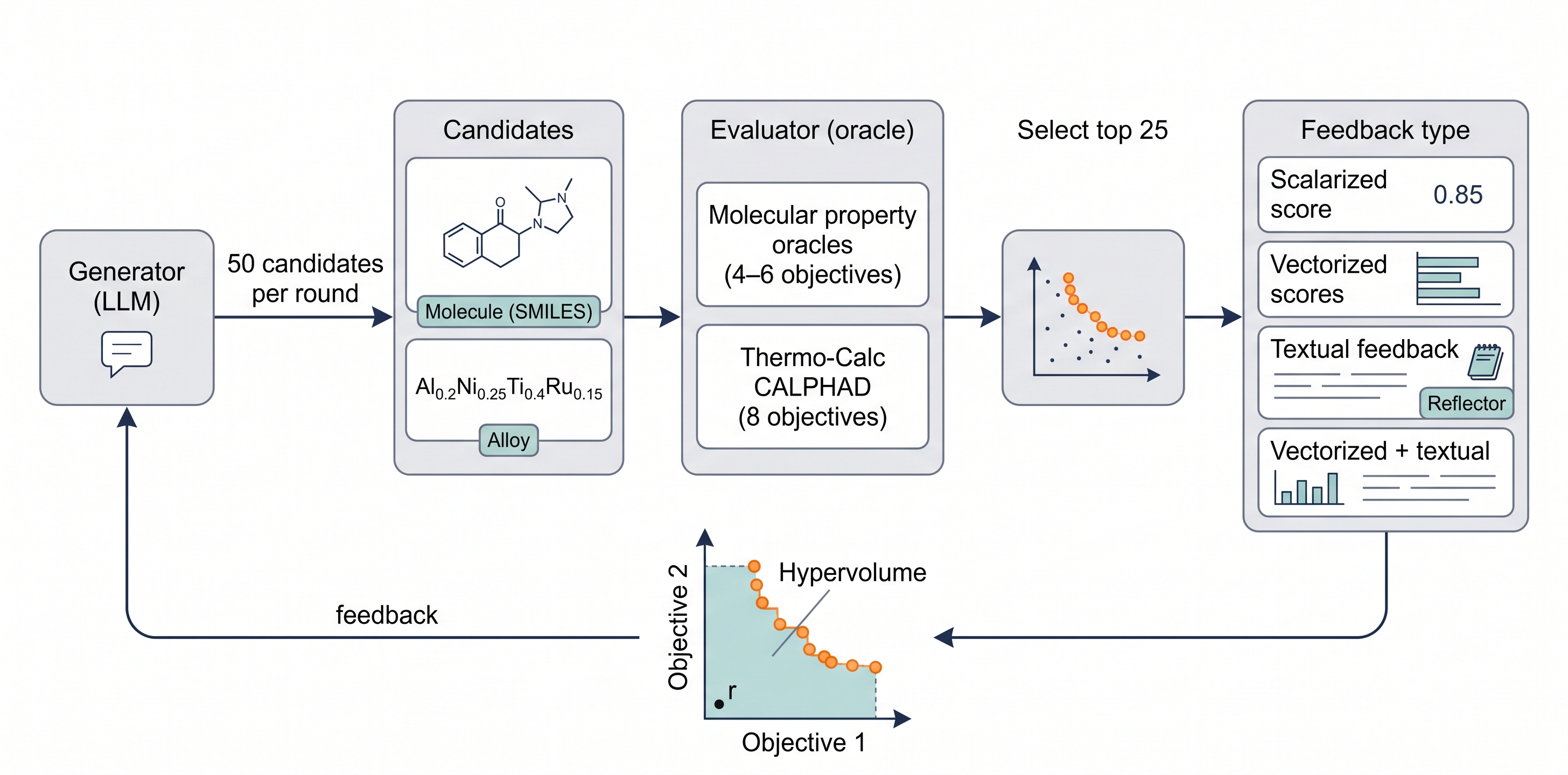}
    \caption{Overview of the agentic workflow and the four feedback types.}
    \label{fig:feedback_comparison}
\end{figure*}
We keep one agentic workflow fixed and vary only the feedback the Generator receives. Each configuration (task, number of objectives, feedback type, and LLM backbone) is run three times, each with a different randomly sampled seed set (Sections~\ref{sec:alloy} and~\ref{sec:mol}). We report the mean and standard deviation over the three runs.

\paragraph{Agentic Workflow:}
We implement the evaluator--optimizer workflow\footnote{https://docs.langchain.com/oss/python/langgraph/workflows-agents} shown in Figure~\ref{fig:feedback_comparison}. It has two components: (1) a \textit{Generator}, an LLM agent that proposes new candidates and revises them based on feedback; and (2) an \textit{Evaluator}, which scores each proposed candidate with the task oracle (Sections~\ref{sec:alloy} and~\ref{sec:mol}). In each round, the 25 top-ranked candidates evaluated so far, including the seed set, are shown to the Generator in the format of the active feedback type (Section~\ref{sec:feedback}). The Generator then proposes 50 new candidates in JSON format. Invalid candidates and candidates that duplicate earlier evaluations are removed, and the rest are sent to the Evaluator, so every oracle call is on a new candidate. Rounds repeat until the budget $B$ is used. We use the same workflow in every experiment, so that differences in performance can be attributed to the feedback type alone. A single-agent loop also keeps the number of LLM calls, and therefore the cost, low.

\paragraph{Feedback Types:}
\label{sec:feedback}
Each feedback type corresponds to a different aggregation function $g$ in Definition~4. We compare four types, listed in increasing order of information content:
\begin{enumerate}[noitemsep]
    \item \textbf{Scalarized score:} each objective is converted to a z-score, signed so that lower is better, and the z-scores are summed into a single penalty score. The 25 candidates with the lowest penalty are shown to the Generator, each with only this score. This is the setup closest to prior agentic work that scalarizes its objectives (e.g., \citet{yang_autonomous_2026}).
    \item \textbf{Vectorized scores:} the 25 candidates are selected by non-dominated sorting, and the Generator sees each with its full set of per-objective scores, so it can see directly which objectives are lagging.
    \item \textbf{Textual feedback:} the 25 candidates are selected by non-dominated sorting. A separate LLM call, the \textit{Reflector}, analyzes the scores and the generated candidates and writes structured feedback with three parts: (i) \textit{rules} about the domain inferred from the scores and the candidates; (ii) a \textit{reflection} explaining why the previous round's candidates succeeded or failed; and (iii) \textit{metadata} containing the round number and the round's gain in HV. The Generator receives this text instead of the scores. The feedback is stored in a persistent memory and updated across rounds, so that knowledge from earlier rounds is carried forward.
    \item \textbf{Vectorized scores + textual feedback:} the 25 candidates are selected by non-dominated sorting, and the Generator receives both the per-objective scores and the textual feedback.
\end{enumerate}

\paragraph{LLM Backbones:}
We run every agentic configuration with two LLM backbones from different providers, Gemini-3.7-Flash and GPT-5.6-Terra.

\paragraph{Baselines:}
\label{sec:baselines}
We compare against three multi-objective evolutionary algorithms: NSGA-II~\cite{deb2002fast}, NSGA-III~\cite{deb2013evolutionary}, and KGB-DMOEA~\cite{ye2022knowledge}, each run with the same seed sets and budget. NSGA-III is generally preferred over NSGA-II for problems with more than about four objectives, because NSGA-II's crowding distance becomes less effective at keeping solutions spread out as the number of objectives grows; NSGA-III instead spreads solutions along a set of Das--Dennis reference directions. KGB-DMOEA was designed for dynamic multi-objective problems: it stores past Pareto-optimal solutions and uses a naive Bayesian classifier to select promising starting populations. Their crossover and mutation operators do not use chemical knowledge: they edit candidate representations without reasoning about chemical structure.

\paragraph{Evaluation Metrics:}
\begin{itemize}[nosep]
    \item \textbf{Hypervolume (HV):} the volume of normalized objective space dominated by the Pareto front of all evaluated candidates and bounded by the task's reference point (Definition~3; Sections~\ref{sec:alloy} and~\ref{sec:mol}). A higher HV means the front is closer to the ideal point, more widely spread, or both.
    \item \textbf{Top-10 TOPSIS score:} in practice, only a few top candidates can be synthesized and tested, so we report the quality of the 10 best candidates. We rank candidates by their TOPSIS score \cite{hwang1981multiple}, computed on the normalized objectives $\tilde{\mathbf{f}}$ with equal weights, and report the mean over the top 10. TOPSIS scores each candidate by its relative closeness to the ideal point and its distance from the anti-ideal point, $C = d^- / (d^+ + d^-) \in [0,1]$. We fix the ideal point at $\mathbf{1}$ and the anti-ideal point at $\mathbf{0}$, so that scores are comparable across runs.
    \item \textbf{Diversity@Top-10:} the top candidates should also differ from one another. For molecules, we report the average pairwise Tanimoto distance ($1 -$ Tanimoto similarity) between the 2048-bit Morgan fingerprints (radius 2) of the top-10 molecules, following PMO~\cite{gao2022sample}. For alloys, we use the continuous form of Tanimoto similarity (Ru\v{z}i\v{c}ka similarity), $\sum_i \min(c_i, c'_i) / \sum_i \max(c_i, c'_i)$, on the mole-fraction vectors $\mathbf{c}, \mathbf{c}'$, and report the average pairwise value of one minus this similarity.
\end{itemize}

\section{Results}

\begin{table*}[h]
\centering
\resizebox{\textwidth}{!}{%
\begin{tabular}{@{}lllccc@{}}
\toprule
\textbf{Objective Setting} & \textbf{Model Backbone} & \textbf{Feedback / Algorithm Type} & \textbf{Hypervolume (HV)} $\uparrow$ & \textbf{Top-10 TOPSIS Score} $\uparrow$ & \textbf{Diversity@top10} $\uparrow$ \\ \midrule
\multirow{11}{*}{4OBJ}    & \multirow{4}{*}{Gemini-3.7-Flash} & Vectorized scores + Textual feedback & \textbf{0.5374} $\pm$ 0.1060         & 0.7751 $\pm$ 0.0509                      & 0.2869 $\pm$ 0.0725               \\
                           &                           & Textual feedback                     & 0.5161 $\pm$ 0.1003                   & \textbf{0.7797} $\pm$ 0.0417            & 0.3006 $\pm$ 0.0797               \\
                           &                           & Vectorized scores                    & 0.4369 $\pm$ 0.1477                   & 0.7267 $\pm$ 0.0913                      & \textbf{0.3497} $\pm$ 0.0719       \\
                           &                           & Scalarized score                     & 0.3546 $\pm$ 0.2304                   & 0.6984 $\pm$ 0.1180                      & 0.2196 $\pm$ 0.0307               \\ \cmidrule(lr){2-6}
                           & \multirow{4}{*}{GPT-5.6-Terra}    & Vectorized scores + Textual feedback & 0.1782 $\pm$ 0.1282                   & 0.5841 $\pm$ 0.0946                      & 0.4412 $\pm$ 0.1668               \\
                           &                           & Textual feedback                     & \textbf{0.2004} $\pm$ 0.1838          & \textbf{0.5990} $\pm$ 0.1127            & \textbf{0.4663} $\pm$ 0.1500       \\
                           &                           & Vectorized scores                    & 0.1847 $\pm$ 0.1222                   & 0.5898 $\pm$ 0.0781                      & 0.4326 $\pm$ 0.1426               \\
                           &                           & Scalarized score                     & 0.1395 $\pm$ 0.0432                   & 0.5765 $\pm$ 0.0340                      & 0.2944 $\pm$ 0.0393               \\ \cmidrule(lr){2-6}
                           & \multirow{3}{*}{Baselines}        & KGB                                  & \textbf{0.0718} $\pm$ 0.0143          & \textbf{0.4912} $\pm$ 0.0122            & 0.6881 $\pm$ 0.1910               \\
                           &                           & NSGA-III                             & 0.0429 $\pm$ 0.0051                   & 0.4707 $\pm$ 0.0122                      & 0.7891 $\pm$ 0.0692               \\
                           &                           & NSGA-II                              & 0.0421 $\pm$ 0.0024                   & 0.4713 $\pm$ 0.0074                      & \textbf{0.8369} $\pm$ 0.0480       \\ \midrule
\multirow{11}{*}{5OBJ}    & \multirow{4}{*}{Gemini-3.7-Flash} & Vectorized scores + Textual feedback & 0.3514 $\pm$ 0.0636                   & 0.7308 $\pm$ 0.0436                      & 0.3411 $\pm$ 0.1034               \\
                           &                           & Textual feedback                     & 0.4143 $\pm$ 0.1055                   & 0.7430 $\pm$ 0.0377                      & \textbf{0.3579} $\pm$ 0.0959       \\
                           &                           & Vectorized scores                    & \textbf{0.4186} $\pm$ 0.0245          & \textbf{0.7640} $\pm$ 0.0166            & 0.3394 $\pm$ 0.0703               \\
                           &                           & Scalarized score                     & 0.1265 $\pm$ 0.1467                   & 0.6286 $\pm$ 0.0754                      & 0.3425 $\pm$ 0.0488               \\ \cmidrule(lr){2-6}
                           & \multirow{4}{*}{GPT-5.6-Terra}    & Vectorized scores + Textual feedback & 0.0068 $\pm$ 0.0021                   & 0.4888 $\pm$ 0.0357                      & \textbf{0.3869} $\pm$ 0.1093               \\
                           &                           & Textual feedback                     & 0.0218 $\pm$ 0.0303                   & 0.5610 $\pm$ 0.0045                      & 0.3687 $\pm$ 0.1250               \\
                           &                           & Vectorized scores                    & \textbf{0.2396} $\pm$ 0.0250          & \textbf{0.6713} $\pm$ 0.0177            & 0.3559 $\pm$ 0.0750               \\
                           &                           & Scalarized score                     & 0.0806 $\pm$ 0.0716                   & 0.5556 $\pm$ 0.0803                      & 0.3565 $\pm$ 0.0209      \\ \cmidrule(lr){2-6}
                           & \multirow{3}{*}{Baselines}        & KGB                                  & \textbf{0.0162} $\pm$ 0.0044          & \textbf{0.4712} $\pm$ 0.0077            & 0.7530 $\pm$ 0.0607               \\
                           &                           & NSGA-III                             & 0.0045 $\pm$ 0.0017                   & 0.4390 $\pm$ 0.0368                      & 0.8082 $\pm$ 0.0937               \\
                           &                           & NSGA-II                              & 0.0088 $\pm$ 0.0057                   & 0.4245 $\pm$ 0.0104                      & \textbf{0.8588} $\pm$ 0.0150       \\ \midrule
\multirow{11}{*}{6OBJ}    & \multirow{4}{*}{Gemini-3.7-Flash} & Vectorized scores + Textual feedback & 0.1156 $\pm$ 0.0389                   & 0.6203 $\pm$ 0.0214                      & \textbf{0.3906} $\pm$ 0.0549               \\
                           &                           & Textual feedback                     & \textbf{0.2272} $\pm$ 0.0208          & \textbf{0.7048} $\pm$ 0.0144            & 0.3268 $\pm$ 0.0553               \\
                           &                           & Vectorized scores                    & 0.2156 $\pm$ 0.0707                   & 0.6755 $\pm$ 0.0343                      & 0.3720 $\pm$ 0.1130     \\
                           &                           & Scalarized score                     & 0.0103 $\pm$ 0.0062                   & 0.5424 $\pm$ 0.0219                      & 0.2930 $\pm$ 0.0921               \\ \cmidrule(lr){2-6}
                           & \multirow{4}{*}{GPT-5.6-Terra}    & Vectorized scores + Textual feedback & 0.0236 $\pm$ 0.0199                   & 0.5364 $\pm$ 0.0233                      & 0.3721 $\pm$ 0.0660               \\
                           &                           & Textual feedback                     & 0.0038 $\pm$ 0.0021                   & 0.5292 $\pm$ 0.0233                      & \textbf{0.4569} $\pm$ 0.0560       \\
                           &                           & Vectorized scores                    & \textbf{0.0546} $\pm$ 0.0198          & \textbf{0.5519} $\pm$ 0.0204            & 0.4347 $\pm$ 0.0517               \\
                           &                           & Scalarized score                     & 0.0190 $\pm$ 0.0183                   & 0.5026 $\pm$ 0.0500                      & 0.3771 $\pm$ 0.1315               \\ \cmidrule(lr){2-6}
                           & \multirow{3}{*}{Baselines}        & KGB                                  & \textbf{0.0022} $\pm$ 0.0016          & \textbf{0.4355} $\pm$ 0.0115            & 0.7737 $\pm$ 0.0645               \\
                           &                           & NSGA-III                             & 0.0008 $\pm$ 0.0002                   & 0.4182 $\pm$ 0.0040                      & \textbf{0.8493} $\pm$ 0.0102       \\
                           &                           & NSGA-II                              & 0.0007 $\pm$ 0.0003                   & 0.4174 $\pm$ 0.0076                      & 0.8377 $\pm$ 0.0434               \\ \bottomrule
\end{tabular}%
}
\caption{PMO Benchmark Results Across Model Backbones (Gemini-3.7-Flash vs. GPT-5.6-Terra). Multi-objective SMILES optimization results across 4-, 5-, and 6-objective formulations ($N=3$ runs, reporting Mean $\pm$ S.D.). Best mean performance per model backbone is bolded.}
\label{tab:merged_smiles_results}
\end{table*}

\begin{table*}[h]
\centering
\resizebox{\textwidth}{!}{%
\begin{tabular}{@{}llccc@{}}
\toprule
\textbf{Model Backbone} & \textbf{Feedback / Algorithm Type} & \textbf{Hypervolume (HV)} $\uparrow$ & \textbf{Top-10 TOPSIS Score} $\uparrow$ & \textbf{Diversity@top10} $\uparrow$ \\ \midrule
\multirow{4}{*}{Gemini 3.7 Flash} & Vectorized scores + Textual feedback & 0.8911 $\pm$ 0.1022 & 0.7046 $\pm$ 0.0035 & 0.0937 $\pm$ 0.0300 \\
 & Textual feedback & 0.9064 $\pm$ 0.0557 & 0.7270 $\pm$ 0.0149 & \textbf{0.1939} $\pm$ 0.0959 \\
 & Vectorized scores & \textbf{0.9598} $\pm$ 0.0097 & \textbf{0.7381} $\pm$ 0.0478 & 0.0799 $\pm$ 0.0281 \\
 & Scalarized score & 0.5669 $\pm$ 0.1871 & 0.6422 $\pm$ 0.0874 & 0.0715 $\pm$ 0.0182 \\
\midrule
\multirow{4}{*}{GPT 5.6 Terra} & Vectorized scores + Textual feedback & 0.5906 $\pm$ 0.1698 & \textbf{0.7242} $\pm$ 0.0340 & 0.1096 $\pm$ 0.0581 \\
 & Textual feedback & \textbf{0.8183} $\pm$ 0.2639 & 0.7229 $\pm$ 0.0196 & \textbf{0.2181} $\pm$ 0.2441 \\
 & Vectorized scores & 0.6589 $\pm$ 0.1233 & 0.6101 $\pm$ 0.0262 & 0.0140 $\pm$ 0.0134 \\
 & Scalarized score & 0.4699 $\pm$ 0.0807 & 0.6916 $\pm$ 0.0685 & 0.0576 $\pm$ 0.0569 \\
\midrule
\multirow{3}{*}{Baselines} & KGB & 0.0013 $\pm$ 0.0001 & \textbf{0.5610} $\pm$ 0.0839 & 0.5599 $\pm$ 0.2005 \\
 & NSGA-III & 0.0572 $\pm$ 0.0303 & 0.4171 $\pm$ 0.0368 & \textbf{0.7637} $\pm$ 0.0165 \\
 & NSGA-II & \textbf{0.0756} $\pm$ 0.0504 & 0.5139 $\pm$ 0.0946 & 0.5195 $\pm$ 0.2026 \\
\bottomrule
\end{tabular}

}
\caption{BCC/B2 High-Entropy Alloy design task with 8-objectives ($N=3$ runs, reporting Mean $\pm$ S.D.) Best performing metrics are highlighted in bold.}
\label{tab:alloy_by_model_results}
\end{table*}

Table~\ref{tab:merged_smiles_results} reports results for the PMO benchmark, and Table~\ref{tab:alloy_by_model_results} for our BCC/B2 alloy design case study.

\paragraph{LLM agents vs.\ evolutionary baselines.}
Across the board, agentic methods beat baseline evolutionary algorithms in final population hypervolume.
On PMO, the best LLM configuration exceeds the best baseline (KGB-DMOEA) by $7.5\times$ with 4 objectives, $26\times$ with 5, and $103\times$ with 6, and 23 of the 24 LLM configurations exceed every baseline; the exception is GPT-5.6-Terra on the 5-objectives task, where textual feedback is ineffective in combination with vectorized scores (HV $0.0068$ versus $0.0162$ for KGB). On alloys, every LLM configuration exceeds every baseline: the lowest LLM HV ($0.4699$) is $6.2\times$ that of the best baseline (NSGA-II, $0.0756$). Every LLM configuration also has a higher Top-10 TOPSIS score than every baseline in both tasks.
One possible explanation is that the LLM's pretrained knowledge lets it propose promising candidates from the start, whereas the evolutionary operators edit candidates without such knowledge. By contrast, all three baselines have more diverse top-10 sets than any LLM configuration. Because the baselines' HV and TOPSIS scores are low, this diversity reflects broad, undirected search rather than a diverse set of strong candidates.

\paragraph{Scalarized vs.\ multiple objectives:}
In every setting, most of the multiobjective feedback types (vectorized, textual, or both) reache a higher HV than scalarized feedback. For Gemini-3.7-Flash, scalarized feedback gives the lowest HV in all four settings; for GPT-5.6-Terra, it gives the lowest HV with 4 objectives and on alloys. For Gemini, the gap grows with the number of objectives: the best per-objective type exceeds scalarized feedback by $1.5\times$ with 4 objectives, $3.3\times$ with 5, and $22\times$ with 6.
This is an expected result, as the strictly multiobjective methods optimize for Pareto front hypervolume, while scalarized reward does not.

Similarly, the multiobjective mostly outperform the scalarized objective in terms of top-10 candidate diversity. The only exception is 5-objective setting, where it is competitive with the other three methods for both backbone models. This outcome is also expected, as the hypervolume objective is likely to be maximized by a diverse population pushing out the Pareto frontier on different dimensions, while the scalarized objective encourages a narrow range of likely-similar high performers.

An unexpected result is that the multiobjective methods produce higher-quality top candidates in terms of scalarized TOPSIS score than the scalarized method that directly optimizes for this quantity. Top-10 TOPSIS scores range from comparable across methods for GPT-5.6 on 4-OBJ to a $1.3\times$ for textual feedback with Gemini on 6-OBJ. What this result suggests is that \textbf{by explicitly optimizing for high-quality populations via Pareto learning, we can produce better quality top candidates with respect to scalarized reward metrics}--a counterintuitive but important insight for this type of inverse design problem.

\paragraph{Best multiobjective method:}

No individual multiobjective method dominates in all settings, metrics and model backbones. HV is varyingly maximized by all three methods (textual feedback, vectorized scores, and the combination of the two). Generally speaking, the combined method is ineffective: it produces the highest HV and top-10 TOPSIS candidates in only one experiment each (Gemini on 4-OBJ PMO and GPT on alloys respectively), and more commonly demonstrates lower scores compared to either of the individual multiobjective methods. In no case does it produce the best top-10 TOPSIS candidates. What this suggests is that there is a complex relationship between the utility of verbalized analysis, raw sub-objective scores, backbone model and task, and that simply combining the two does not suffice to capture the utility of both methods.

\paragraph{Differences between backbones:}
Gemini-3.7-Flash reaches a higher HV than GPT-5.6-Terra with the same feedback type in 15 of 16 comparisons (the exception is scalarized feedback with 6 objectives), and its best configuration is higher in every setting (e.g., $0.5374$ vs.\ $0.2004$ with 4 objectives, and $0.9598$ vs.\ $0.8183$ on alloys). Gemini benefits from textual feedback at every objective count, whereas GPT-5.6-Terra benefits from it only with 4 objectives and on alloys; with 5 and 6 objectives, its HV with textual feedback falls below that with scalarized feedback. On molecules, Gemini has a higher Top-10 TOPSIS score for every feedback type, while GPT-5.6-Terra produces more diverse top-10 molecules for the same feedback type in 11 of 12 comparisons. On alloys, the two backbones have similar Top-10 TOPSIS scores ($0.6923$--$0.7480$).

\section{Discussion and Conclusion}
\begin{displayquote}
``The most prized workers will be those who can decode a sea of outputs, spot the meaningful signal and translate it into action that others understand and trust.'' \cite{gilman_how_2026}
\end{displayquote}

A key takeaway from our study is that explicit multiobjective Pareto front optimization produces both stronger and more diverse solutions than the more conventional approach of optimizing with respect to a single scalarized objective. The value of verbalized analysis as an intermediate feedback mechanism between the generator and the raw reward scores is ambiguous, with marginal benefit in some instances but not in others. We implement one very specific realization of this concept; further work is needed to explore what kinds of verbal feedback might lead to more consistent improvements over raw multiobjective reward vectors.

More generally, our results support the idea of using agentic ASD systems as a means to populate the Pareto front of potential solutions for a given scientific problem, rather than proposing individual solutions per se. LLMs (and agentic systems built around them) are unreliable, and there is significant debate about whether such systems are truly capable of exceeding humanity's existing knowledge clozure \cite{kambhampati_neither_2025, bisht_agentic_2026, zahavy_position_2026}. An agent that populates the Pareto front can expose the trends and trade-offs in the solution space, making it clearer what the agent has found and how it relates to existing knowledge, but ultimately reserving decision-making responsibility for the supervising human domain expert.

\paragraph{Conclusion and future work}
This work compares the performance of several reward feedback representations in iterative agentic multiobjective black-box optimization on two materials design case studies.
Under a budget of 1,000 oracle calls, LLM-powered agents reach far higher HV than evolutionary baselines in both tasks, multiobjective feedback consistently outperforms scalarized feedback, while the most effective form of multiobjective feedback depends on both the backbone and the problem.
Future work might focus on effectively visualizing the generated fronts for domain experts, on extending the approach to account for measurement uncertainty , and on assessing whether the reasoning traces produced by the agent are a reliable signal of solution quality.

\section*{Limitations}
Our results are based on $N=3$ random trials, which is quite standard ~\cite{colas2019hitchhiker} per configuration seed variation. However, in our results, several configurations have large standard deviations, so small differences between feedback types should be read as ties. We use two closed LLM backbones that differ in training data, post-training, and scale, so we cannot isolate which of these factors causes the differences between them; controlled comparisons, such as open models that share a base model but differ in post-training, would be needed. We study two design problems, which differ in more than the structure of their search spaces (e.g., number of objectives, oracle type, and seed-set size), so our conclusions about problem structure are suggestive rather than general. Only the textual feedback conditions receive the round's HV gain in their metadata, which may contribute to their performance alongside the textual format itself. Finally, all candidates are evaluated with computational oracles (Thermo-Calc simulations and learned property models) rather than experiments, and we use a single oracle budget of 1,000 calls.

\bibliography{references}

\appendix
\clearpage
\section{Appendix}

\subsection{SE-MOBO Definitions}
\label{sec:prelim}

\paragraph{Definition 1 (Search Space and Normalized Oracle): }
Let $\mathcal{X}$ be a search space, which may be discrete (e.g., molecules) or continuous (e.g., alloy compositions), and let $\mathbf{f} = (f_1, \ldots, f_m) : \mathcal{X} \to \mathbb{R}^m$ be a vector-valued oracle. We treat every call to $\mathbf{f}$ on a new candidate as expensive, and denote by $B \in \mathbb{N}$ the oracle budget, i.e., the maximum number of oracle calls permitted in one optimization run.

Each raw objective $f_i$ is either maximized or minimized. Let $\phi: \mathbb{R}^m \to [0, 1]^m$ be a normalization map, defined separately for each problem (Sections~\ref{sec:alloy} and~\ref{sec:mol}), that scales each objective to $[0, 1]$ and flips minimized objectives, so that higher values of $\tilde{f}_i$ are better for every objective. We write $\tilde{\mathbf{f}}(x) = \phi(\mathbf{f}(x))$, and all dominance and HV computations below use $\tilde{\mathbf{f}}$.

\paragraph{Definition 2 (Dominance and Pareto Front): }
Given two candidates $x^a, x^b \in \mathcal{X}$, we say $x^a$ dominates $x^b$, denoted by $x^a \succ x^b$, if and only if:
\begin{center}
    $\forall i \in \{1, \ldots, m\}, \tilde{f}_i(x^a) \ge \tilde{f}_i(x^b)$ \\
    and \\
    $\exists j \in \{1, \ldots, m\}, \tilde{f}_j(x^a) > \tilde{f}_j(x^b)$
\end{center}
Given a set of evaluated candidates $\mathcal{A} \subseteq \mathcal{X}$, the Pareto front is the set of non-dominated solutions:

$\mathrm{PF}(\mathcal{A}) = \{ x^* \in \mathcal{A} \mid \nexists\, x \in \mathcal{A} : x \succ x^*\}$

\paragraph{Definition 3 (Hypervolume (HV) Indicator): }
Let $\mathbf{r} \in \mathbb{R}^m$ be a reference point such that $\tilde{f}_i(x) \ge r_i$ for all $x \in \mathrm{PF}(\mathcal{A})$ and all $i$. The hypervolume indicator is the Lebesgue measure of the region in $\mathbb{R}^m$ dominated by $\mathrm{PF}(\mathcal{A})$ and bounded by $\mathbf{r}$:

$\mathrm{HV}(\mathcal{A};\mathbf{r}) = \lambda_{m} \left[ \bigcup_{x \in \mathrm{PF}(\mathcal{A})} \prod_{i=1}^{m} [r_{i}, \tilde{f}_{i}(x)] \right]$

where $\lambda_m$ denotes the $m$-dimensional Lebesgue measure. A larger HV means the front is closer to the ideal point, spread more widely across the objectives, or both.

\paragraph{Definition 4 (Information State): }
After each round $t$, the learning algorithm maintains an information state $\mathcal{M}_t$, which is a possibly lossy compression of all evaluations observed up to step $t$:

$\mathcal{M}_t = g(\{ (x_s, \mathbf{f}(x_s)) \}_{s \le t} \cup \{ (x, \mathbf{f}(x)) \}_{x \in \mathcal{S}_0}),$

where $g$ is an aggregation function. In our experiments, each feedback type corresponds to a different choice of $g$ (Section~\ref{sec:feedback}). The information state is bounded by $|\mathcal{M}_t| \le C$ for some capacity $C$ specific to the algorithm. In classical evolutionary methods, $\mathcal{M}_t$ is the current population $P_t$ of $N$ candidates selected by non-dominated sorting. In Bayesian methods, $\mathcal{M}_t$ is a surrogate model $\hat{\mathbf{f}}_t$ fitted on all prior observations, which means $C$ is unbounded. In LLM-based methods, $\mathcal{M}_t$ is limited by the finite context window.

\paragraph{Definition 5 (SE-MOBO Problem): }
Given $(\mathcal{X}, \mathbf{f}, m, \mathcal{S}_0, B, \mathbf{r})$, the sample-efficient multi-objective black-box optimization problem is:

\begin{center}
$\max_{\mathcal{A} \subset \mathcal{X} \setminus \mathcal{S}_0,\, |\mathcal{A}| \le B}\; \mathrm{HV}(\mathcal{A} \cup \mathcal{S}_0;\, \mathbf{r})$
\end{center}

The set $\mathcal{A}$ is built over rounds. In each round $t$, the algorithm uses its current information state $\mathcal{M}_{t-1}$ to propose a batch of $k = 50$ new candidates, $X_t = \pi(\mathcal{M}_{t-1})$, where $\pi$ is the algorithm's proposal policy (for our LLM methods, the Generator). Each valid, previously unseen candidate is then evaluated by the oracle, and each evaluation counts toward the budget $B$. Evaluations of the seed set $\mathcal{S}_0$ do not count toward $B$.

\subsection{Prompts}
\begin{aiprompt}[breakable]{A.2.1: System prompt for SMILES generation}
You are an expert medicinal chemist. Your task is to propose novel small molecules represented as SMILES strings that optimize multiple target objectives.

Respond ONLY with a JSON object containing a list of SMILES strings.
\end{aiprompt}

\begin{aiprompt}[breakable]{A.2.2: System prompt for Alloy generation}
You are an expert computational materials scientist and alloy design agent searching for novel BCC/B2 High-Entropy Alloys (HEAs).
Your objective is to propose stoichiometric compositions of multi-principal element alloys that achieve high service temperatures, good phase stability, low density, high elemental abundance, low market concentration (HHI), and minimal lattice mismatch.

Strict Instructions:
1. Return strictly valid JSON only. Do not include markdown headers, prose, or explanations.
2. Structure your response as {"compositions": ["Formula1", "Formula2", ...]}.
3. Every formula must be a valid chemical composition using allowed elements: Al, Co, Cr, Cu, Fe, Hf, Mn, Mo, Nb, Ni, Ta, Ti, V, W, Zr.

\end{aiprompt}

\begin{aiprompt}[breakable]{A.2.3: Prompt for creating the Textual Feedback}
You are a Senior [Domain Expert Lead] acting as a Scientific Editor for an autonomous [Design / Discovery] system.

Your job is to maintain a structured 'Scientific Memory' with exactly two fields:

1. 'rules': (list of strings) Accumulated heuristics and design correlations that have held across multiple rounds — e.g., "[Illustrative Domain Rule: e.g., increasing parameter X beyond Y consistently degrades objective Z]". Prune rules that have been falsified; add new ones observed this round.
2. 'self reflection': (string) A focused, objective-level diagnosis of WHY the previous round's candidates underperformed — name the specific objective(s) and physical/structural reason(s). Be concrete: "[Illustrative Failure Diagnosis: e.g., Round N proposals improved objective A but sacrificed objective B due to feature C]".

Output strictly valid JSON with only these two keys: {"rules": [...], "self reflection": "..."}

\end{aiprompt}

\subsection{Example of Textual feedback}
\begin{aioutputjson}{}
{
  "rules": [
    "2-(Piperidin-4-ylamino)pyrimidine substituted at C4 with compact heteroaryls (5-acetylpyridin-2-yl, 5-fluoropyridin-3-yl, 1-alkylpyrazol-4-yl, or 3,4-dihalophenyl) provides the optimal multi-parameter balance (GSK3b >= 0.65, JNK3 >= 0.65, QED > 0.85, SA > 0.81, DRD2 < 0.10).",
    "Substitution at the C5 position of the core pyrimidine ring with halogens (5-F, 5-Cl) or nitriles (5-CN) severely impairs kinase potency (GSK3b <= 0.36, JNK3 <= 0.49) regardless of C4 and C2 substituents.",
    "N-methylation of the piperidin-4-yl motif (1-methylpiperidin-4-ylamino) consistently increases DRD2 liability (DRD2 > 0.20-0.30) without enhancing GSK3b or JNK3 affinity compared to unsubstituted piperidin-4-yl.",
    "Fused bicyclic groups at C4 (1H-indazole-5-yl, azaindole, indole) maximize GSK3b (0.75-0.92) and JNK3 (0.65-0.70), but compress QED below 0.70 and elevate DRD2 cross-reactivity.",
    "Primary 4-aminopiperidine attached directly to C2 of unsubstituted pyrimidine remains the essential pharmacophore for balancing high JNK3/GSK3b dual potency and synthetic accessibility (SA > 0.80)."
  ],
  "self reflection": "Round 8 explored C5 core-pyrimidine halogenation/cyanation and piperidine N-methylation to tune selectivity and logP, but these modifications sharply degraded kinase potency (C5-F/Cl/CN dropped GSK3b to 0.30-0.36 and JNK3 to 0.08-0.49) and elevated DRD2 off-target risk (N-methylpiperidine raised DRD2 to 0.28). In contrast, C4 modifications like 5-acetylpyridin-2-yl and 1-cyclopropylmethylpyrazol-4-yl succeeded in achieving dual GSK3b/JNK3 > 0.65 while preserving QED > 0.83 and suppressing DRD2.",
  "metadata": {
    "round": 8,
    "success rate": 0.113
  }
}

\end{aioutputjson}

\subsection{Cost of experiments}
We used OpenAI API and Google API to run our experiments with GPT-5.6-Terra and Gemini-3.7-Flash. The final experiment cost us about a total of $\$101$ with $\$33$ for Gemini and $\$68$ for GPT.

\subsection{Generative AI use}
Some project code was written with assistance from Claude Code.

\end{document}